\documentclass[10pt,twocolumn,letterpaper]{article}

\usepackage[pagenumbers]{cvpr} % To force page numbers, e.g. for an arXiv version
\usepackage{tabularx}
\usepackage{array}
\usepackage[T1]{fontenc}

\usepackage{algorithm}
\usepackage{algorithmic}
\usepackage{multirow}
\usepackage{makecell}
\usepackage{array}
\usepackage{siunitx}
\usepackage{threeparttable}
\usepackage{placeins}

\newcommand{\method}{\textsc{CADRE}\xspace}

\makeatletter
\newcommand{\bibcolumnbreakat}[1]{%
  \pretocmd{\bibitem}{%
    \ifnum\value{NAT@ctr}=#1\relax
      \if@firstcolumn\newpage\fi
    \fi
  }{}{}%
}
\makeatother

\definecolor{cvprblue}{rgb}{0.21,0.49,0.74}
\usepackage[pagebackref,breaklinks,colorlinks,allcolors=cvprblue]{hyperref}

\def\confName{CVPR}
\def\confYear{2027}

\title{Diagnosis-Guided Recovery from Curriculum Stalls in Agentic Robot\\Reinforcement Learning}

\author{
Hui Yang$^{1,2}$ \qquad
Wei Sun$^{1}$ \qquad
Licheng Zhong$^{2}$ \qquad
Gim Hee Lee$^{2}$\\[6pt]
$^{1}$Hunan University \qquad
$^{2}$National University of Singapore
}

\begin{document}
% Title plus a full-width teaser on the first page. A figure* would float to page 2,
% so the teaser is set inside the title block.
\twocolumn[{%
        \renewcommand\twocolumn[1][]{#1}%
        \maketitle
        \begin{center}
            \centering
            \captionsetup{type=figure}
            \includegraphics[width=\textwidth]{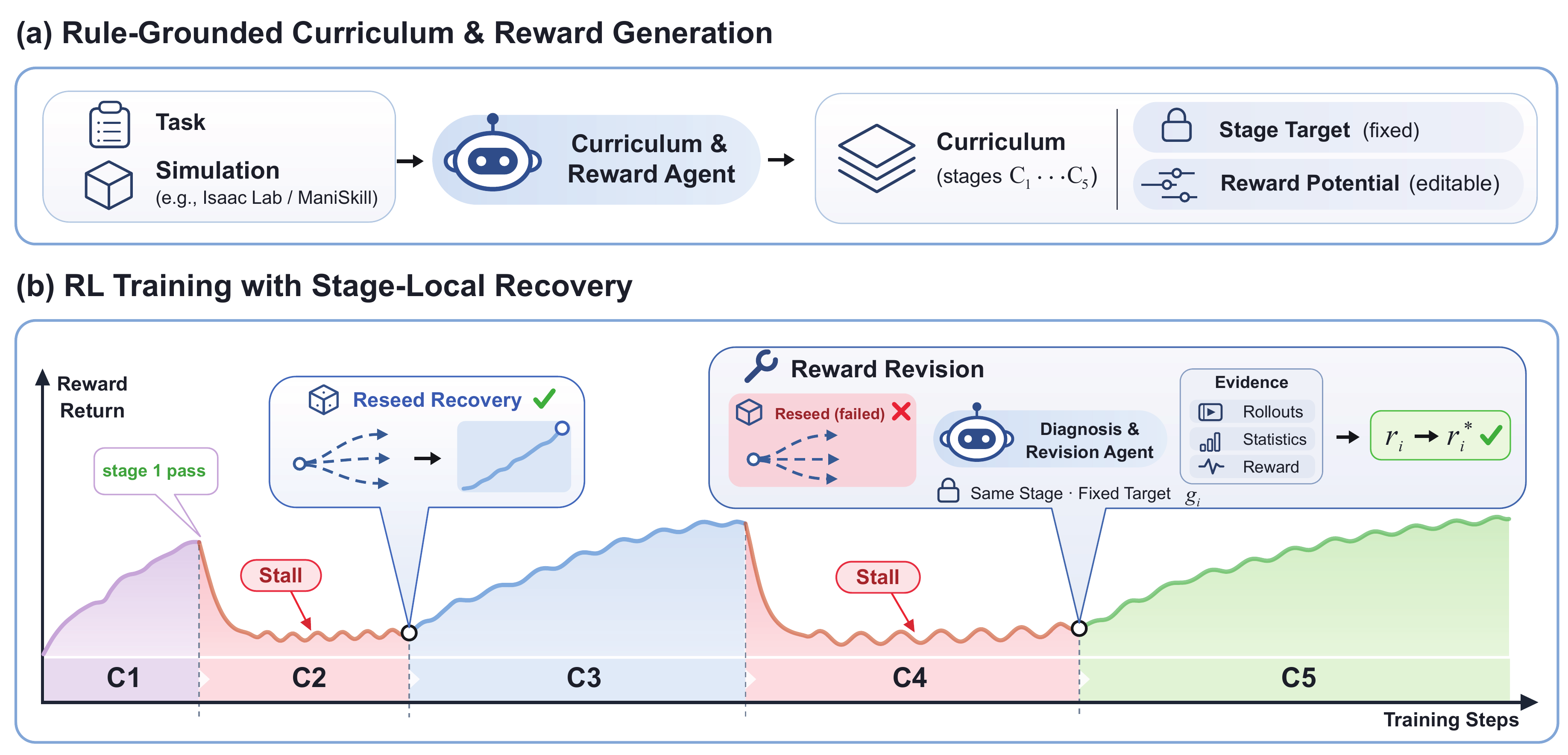}\vspace{1em}
            \captionof{figure}{\textbf{\method{}: curriculum learning with stage-local recovery.}
                Task scenes and specifications guide rule-grounded curriculum and reward
                generation. During training, unchanged-reward seed retries and
                evidence-guided reward revision recover stalled transitions while
                preserving the stage target. The learning curves are schematic.}\vspace{1em}
            \label{fig:teaser}
        \end{center}%
    }]
\begin{abstract}
Robotic reinforcement learning often stalls at transitions between
intermediate skills, but low task success alone reveals neither where
progress breaks down nor how to restore it.
This limited feedback makes reward repair difficult to target and assess
since higher reward does not necessarily reflect progress toward the intended behavior. We introduce \method{}, an agentic framework that addresses this ambiguity
through a curriculum of verifiable physical milestones.
Each stage pairs a fixed behavioral target with an editable reward potential
to separate what the policy must achieve from the learning signal used to guide it.
This separation allows \method{} to use rollout and reward evidence
to localize blocked physical transitions and revise the affected stage reward
without changing the criterion for success.
Candidate repairs start from a shared learner state and are evaluated
against the unchanged milestone to compare their effects on physical progress.
The selected repair supports continued training from previously learned behavior.
The curriculum thus provides a common structure for locating failures
and testing targeted interventions that restore progress toward the original task. The project page is available at \url{https://huiyang0613.github.io/CADRE-page/}.
\end{abstract}

\section{Introduction}
\label{sec:intro}

Large language models (LLMs) have enabled agents to generate executable
rewards~\cite{ma2024eureka,xie2024text2reward,gao2025rfagent,srivastava2026rosetta},
construct learning curricula~\cite{ryu2025curricullm,zhu2026aura},
and automate robotic reinforcement learning (RL)
workflows~\cite{li2026harbor,xiao2026enpire}. Even with these capabilities,
training can stall at a transition between intermediate skills.
A policy may reliably grasp and lift an object but fail to complete placement.
Low task success alone cannot distinguish a failure to reach the destination
from a loss of support during placement or a failure to release the object.
These distinct failures require targeted interventions whose effectiveness
must be judged by whether they restore the intended physical transition.
Reliable training automation must therefore locate where progress breaks down
and verify whether an intervention resolves that failure.

Reliable recovery requires a stable criterion that distinguishes behavioral
improvement from changes in the reward signal. Each reward revision must
therefore be evaluated against a fixed behavioral target to determine whether
it restores progress.
Changing an intermediate objective during revision can make apparent
progress reflect an easier objective.
Comparing candidates trained from different learner states can
mix the effects of the reward change with those of prior training.
Restarting every candidate from
scratch makes comparison possible but repeatedly pays the cost of
acquiring earlier skills. These considerations motivate a common
structure to locate failures, restrict interventions, and verify repairs while reusing learned behavior.

We introduce \method{}, a \emph{Curriculum-Aware Diagnosis and Recovery
Engine}. Our central insight is that \textbf{a curriculum of fixed
physical milestones provides a common reference for failure localization,
local intervention, and recovery verification}. To build this structure,
\method{} generates stages from physical interaction primitives under
rules governing event order and compatibility with task requirements.
Each stage introduces a physical event and separates an immutable
\emph{stage target}, which defines the behavior to attain, from an editable
\emph{stage potential}, which guides learning toward it. This separation
allows the learning signal to be revised while keeping the milestone used
to judge progress unchanged.

\method{} first responds to a training stall by retrying the unchanged
reward with new exploration seeds to test whether exploration alone can
restore progress.
Persistent stalls prompt diagnosis from synchronized visual and physical
rollouts, stage-attainment histories, and reward diagnostics. 
The agent identifies the earliest blocked event and determines whether
the transition was attempted but failed or could not be attempted because
its prerequisites were never established.
This diagnosis informs a failure hypothesis and an alternative explanation,
which the agent records with a predicted behavioral change before proposing repairs.
The agent generates two repair candidates from complementary sources of evidence.
A history-conditioned revision uses the current reward and previous
interventions to propose a targeted change.
An evidence-only redesign constructs an alternative directly from
physical failure evidence without access to the current reward implementation.

Candidate repairs are restricted to the stalled stage and evaluated from
a common stage-entry learner state under matched training budgets. The
stage target remains fixed, so each candidate must demonstrate progress
on the same physical milestone. Earlier milestones are also evaluated to
monitor regression. The selected reward and learner state resume
curriculum training, reusing the skills acquired before the stalled stage.
This procedure connects a diagnosis to a bounded intervention and an
observable recovery outcome. Our evaluation on robotic manipulation
tasks shows improved full-task completion and training efficiency on
challenging manipulation sequences.

Our contributions are:

\begin{itemize}
    \item \textbf{Physical milestones as a recovery structure.}
    We formulate curriculum stages with fixed behavioral targets and
    editable reward potentials, providing a shared reference for locating
    failures and verifying repairs.

    \item \textbf{Diagnosis tied to physical transitions.}
    We connect rollout and reward evidence to explicit failure hypotheses
    and behavioral predictions that guide targeted revision and
    evidence-only redesign.

    \item \textbf{Controlled stage-local recovery.}
    We compare reward interventions from a common stage-entry learner
    state under unchanged targets and matched budgets, then continue
    training from the selected learner state.
\end{itemize}

\section{Related Work}
\label{sec:related}

\noindent \textbf{Language-guided reward design.}
Language models specify rewards through behavioral
scoring~\cite{kwon2023reward}, language-to-reward
translation~\cite{yu2023language}, and executable reward
synthesis~\cite{xie2024text2reward,ma2024eureka}. Subsequent methods
refine rewards using training feedback~\cite{song2023selfrefined-key},
evolutionary search~\cite{li2025rstar,hazra2025revolve}, or
sim-to-real adaptation~\cite{ma2024dreureka}. Vision-language models
also provide visual rewards and preference
labels~\cite{rocamonde2024vlmrm,wang2024rlvlmf}.
Reward misspecification and hacking remain concerns when optimizing
behavioral proxies~\cite{pan2022misspecification,skalse2022hacking}.
These concerns motivate evaluating learned behavior against criteria
that remain fixed as reward guidance changes.

\smallskip
\noindent \textbf{Curricula and task structure.}
Curriculum learning organizes training through intermediate tasks
or initial-state
distributions~\cite{bengio2009curriculum,florensa2017reverse,narvekar2020curriculum}.
CurricuLLM generates subtasks and transfers policies between
them~\cite{ryu2025curricullm}, while Eurekaverse generates progressively
challenging environments~\cite{liang2024eurekaverse}.
Voyager and Agentic Skill Discovery extend language-guided skill
acquisition to open-ended
exploration~\cite{wang2024voyager,zhao2024agentic}.
Reward machines and their hierarchies represent task structure
through events and
subgoals~\cite{icarte2018rewardmachines,furelos2023hierarchies},
and DrS learns reusable dense rewards from stage
structure~\cite{mu2024drs}.
\method{} uses physical milestones both to organize learning and to
provide fixed references for locating failures and assessing recovery.

\smallskip
\noindent \textbf{Agentic RL and failure recovery.}
HARBOR coordinates robot RL through parallel reward trials, rollout
inspection, and reusable experience~\cite{li2026harbor}.
RDA combines task decomposition, visual trajectory evaluation, and
iterative reward revision~\cite{lee2026rda}.
Auto MC-Reward analyzes trajectories to refine
rewards~\cite{li2024automcreward}, while AHA and ARMOR use
vision-language models to detect and explain manipulation
failures~\cite{duan2025aha,qi2026armor}. Diagnostic-driven refinement
further uses training statistics and a failure taxonomy to guide
reward changes~\cite{wang2026diagnostic}.
Parameter reuse and efficient reward selection are also studied in
population-based training and
ORSO~\cite{jaderberg2017pbt,zhang2025orso}.
Variability in RL outcomes makes controlled evaluation
essential~\cite{henderson2018matters,agarwal2021precipice}.
\method{} connects diagnosis to the earliest blocked curriculum event
and compares stage-local reward interventions from a shared learner
state under matched budgets and a fixed behavioral target.
\section{Our Method}
\label{sec:method}

\subsection{Problem Formulation and Overview}
\label{sec:method:setting}

\begin{figure*}[t]
  \centering
  \includegraphics[width=\textwidth]{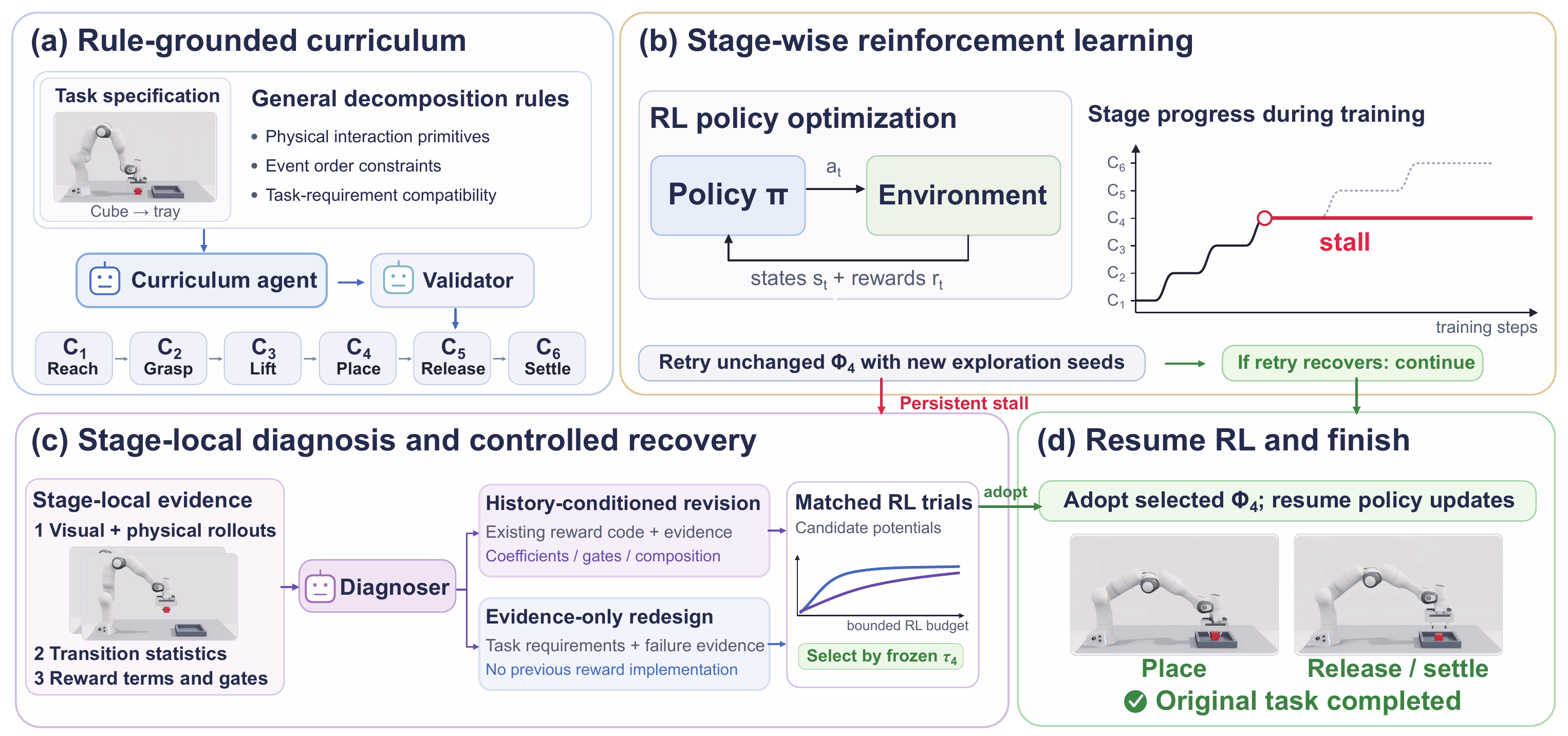}
  \caption{\textbf{Overview of \method{}.}
  \textbf{(a)} A curriculum agent generates stages under physical interaction
  rules; a validator checks them against the task decomposition and a captured
  success state. 
  \textbf{(b)} In the illustrated \emph{Place Cube in Tray} task, learning stalls between
  lifting and placing. The unchanged reward is retried with new exploration
  seeds from the stage-entry anchor $\mathcal A_4$.
  \textbf{(c)} Persistent stalls trigger diagnosis from visual and physical
  rollouts, transition statistics, and reward diagnostics. A history-conditioned
  revision and an evidence-only redesign train from $\mathcal A_4$ under matched
  budgets and are evaluated against the fixed target $\tau_4$.
  \textbf{(d)} The selected reward and learner state resume training through
  placement, release, and settling to complete the original task.}
  \label{fig:overview}
\end{figure*}

We study reinforcement learning for robotic manipulation in a task scene
$\mathcal E$. The task specification $\mathcal T$ defines the observation
and action spaces along with the initial-state distribution and success
criterion. Given $\mathcal E$ and $\mathcal T$, \method{} learns a policy
$\pi_\theta$:
\begin{equation}
  (\mathcal E,\mathcal T)
  \xrightarrow{\text{\method{}}}\pi_\theta,
  \qquad a_t\sim\pi_\theta(\cdot\mid o_t),
  \label{eq:method-io}
\end{equation}
where $o_t$ contains robot and scene observations and $a_t$ denotes the
robot action. \cref{fig:overview} illustrates how LLM agents construct
a curriculum with stage-specific rewards and use training feedback to
diagnose stalled transitions. The agents revise the affected rewards
to help the policy advance through the curriculum toward the original
task objective of maximizing success over the initial-state
distribution.

\subsection{Curriculum and Reward Generation}
\label{sec:method:curriculum}

% Given the task specification and measured scene information, an
% initialization agent identifies $K$ physical relations and jointly
% generates reward programs and an ordered curriculum. Each program returns
% a relation score $c_{k,t}\in[0,1]$ and named progress diagnostics; the
% interpreted scores form the initial task reward
% $R_{0,t}=\sum_{k=1}^{K}c_{k,t}$. The same rule set is applied unchanged across all evaluated tasks. Rules are defined by physical interaction type: direct grasping, manipulation with a held tool, and manipulation through a pushed tool. Task requirements and measured scene geometry determine which rules apply and instantiate their predicates and thresholds.
% Generation rules require each stage to introduce one physical event,
% specify the relation to attain rather than the motion, and use success
% tolerances or looser ones when requiring a task-success relation. Each
% held object or tool is first reached through alignment, coupling, and
% lift stages, and a tool pushed without a grasp through alignment and
% contact. Relocating an object further requires a transport stage that
% carries it, or moves it with its tool, toward its destination before the
% destination relation is required. A held object is released directly
% after it is placed; when another object follows, the gripper withdraws
% and then approaches that object before aligning with it. The complete
% rules C1--C10 are listed in the supplement.

\smallskip
\noindent{\textbf{Task decomposition.}
Given the task specification and measured scene information, an
initialization agent identifies $K$ physical relations and jointly
generates their reward programs and an ordered curriculum.
Each program returns a relation score $c_{k,t}\in[0,1]$ with
named progress diagnostics.
The interpreted scores define the initial task reward
$R_{0,t}=\sum_{k=1}^{K}c_{k,t}$.
The curriculum uses intermediate physical targets to guide learning
toward these task relations.}

\smallskip
\noindent{\textbf{Curriculum construction.}
The agent constructs the curriculum using a fixed rule set shared across
all evaluated tasks.
These rules cover direct grasping and manipulation through either a held
or pushed tool.
Task requirements and measured scene geometry determine the applicable
rules and instantiate their predicates and thresholds.
Each stage introduces one physical event and specifies the relation to
attain rather than the motion to execute.
A stage that requires a task-success relation uses the corresponding
success tolerances or looser ones. The rules order these events according to their physical prerequisites.
An object or tool that must be held requires alignment, coupling and lift
stages.
A tool pushed without a grasp requires alignment followed by contact.
Object relocation requires a transport stage before the destination
relation is enforced.
This stage moves the object toward its destination either directly
or through its tool.
A held object must be released immediately after placement.
Before interaction with another object, the gripper must withdraw and
approach that object before alignment.
The complete rules C1-C10 appear in the supplementary material.}

\smallskip
\noindent{\textbf{Stage rewards.}
Each intermediate stage $m=1,\ldots,M$ is represented by
$C_m=(\tau_m,\Phi_m,H_m,h_m)$.
The physical-state target $\tau_m$ defines the required relation, and
$h_m$ specifies how long it must hold.
The potential $\Phi_m$ guides learning within the stage horizon $H_m$.
The agent constructs this potential from progress terms
$f_{m,j,t}\in[0,1]$ drawn from the generated diagnostics and scores of
the current or earlier target programs.
Nonnegative mixture weights define the potential and its associated
shaped reward~\cite{ng1999policy}:}
% \begin{align}
%   \Phi_{m,t}&=\sum_j w_{m,j}f_{m,j,t},\quad
%   w_{m,j}\geq0,\quad\sum_j w_{m,j}=1,
%   \label{eq:potential}\\
%   r_t^{(m)}&=b_{m,t+1}+\gamma\widetilde\Phi_{m,t+1}-\Phi_{m,t}.
%   \label{eq:stage-reward}
% \end{align}
\begingroup
\begin{subequations}
\begin{align}
  \Phi_{m,t}
  &= \sum_j w_{m,j}f_{m,j,t},
  \label{eq:potential}\\
  r_t^{(m)}
  &= b_{m,t+1}+\gamma\widetilde\Phi_{m,t+1}-\Phi_{m,t},
  \label{eq:stage-reward}
\end{align}
\end{subequations}
\endgroup
{where the mixture weights satisfy $w_{m,j}\geq0$ and
$\sum_j w_{m,j}=1$.}
Here, $\gamma$ is the discount factor.
The attainment bonus $b_{m,t+1}$ equals one when $\tau_m$ has held for
$h_m$ consecutive steps and is zero otherwise.
Meeting this hold requirement ends the episode.
The continuation potential $\widetilde\Phi$ is zero at true termination
and retains its value at time limits.
During recovery, targets and mixture weights remain fixed to preserve
the behavioral criterion and reward composition.
Revised diagnostics are bound to the current stage.

\smallskip
\noindent{\textbf{Validation and progression.}
Before training, a validator checks program execution and prerequisite
order and audits rule compliance against the task decomposition and
captured initial and goal states.
At entry to each stage, the learner saves its state as an anchor
$\mathcal A_m$ for recovery.
It advances to the next stage when the target attainment rate on a fixed
validation pool reaches a predefined threshold.
All stage targets are evaluated to support failure diagnosis throughout
training.
After the intermediate stages, the learner trains on the task reward
$R$ initialized to $R_0$.
The original success predicate $\mathcal S(s)\in\{0,1\}$ remains the
criterion for task performance.
The supplementary material provides further generation rules and
training details.}

\subsection{Stage-Local Failure Diagnosis}
\label{sec:method:diagnose}
\label{sec:method:localize}

\method{} monitors stage-target attainment over a bounded evaluation
window. Repeated failure to advance triggers recovery, while improving
target rates extend the window. A separate trigger detects prerequisite
regression shortly after promotion. The stalled checkpoint and its
recorded episodes are preserved as evidence, while recovery restores the
stage-entry learner state:
\begin{equation}
  \mathcal A_m=(\Theta_m^0,\Omega_m^0,\Xi_m^0),
  \label{eq:stage-anchor}
\end{equation}
where $\Theta_m^0$ denotes learner parameters, $\Omega_m^0$ the optimizer
state, and $\Xi_m^0$ the saved random-stream states at entry to stage $m$.
The recovery triggers are detailed in the supplementary material.

For an ordinary stall, \method{} first retries the current reward with
distinct exploration seeds $z_i$. Each branch starts from:
\begin{equation}
  \mathcal L_{m,0}^{(i)}=
  \bigl(\Theta_m^0,\Omega_m^0,
  \operatorname{Reseed}(\Xi_m^0,z_i)\bigr),
  \label{eq:reseed-initialization}
\end{equation}
sharing learner parameters and optimizer state while reseeding policy
sampling and reset samplers. We adopt the learner state of the branch
that reaches the fixed promotion criterion in the fewest training
updates. 
The diagnosis agent examines the persistent failure when no candidate
meets the promotion criterion. 
As described in the supplementary material, prerequisite regression triggers diagnosis
directly.

The agent receives stage-local evidence $\mathcal E_m$: evaluation
histories, recorded trajectories with synchronized visual and physical
observations, and the expanded learner signal exposing reward components,
gates, and aggregation. An intervention memory $\mathcal M_m$ supplies
earlier hypotheses, reward changes, and measured outcomes. The diagnosis:
\begin{equation}
  \mathcal D_m=\operatorname{Diagnose}(\mathcal E_m,\mathcal M_m)
  \label{eq:diagnosis-map}
\end{equation}
identifies the earliest blocked event and states a failure
hypothesis, an alternative explanation, a predicted behavioral change,
and a criterion for testing that prediction. These outputs are recorded
before candidate training and guide reward revisions in
\cref{sec:method:trials}.
Evidence preparation and memory retrieval are detailed in the supplementary material.

\subsection{Reward Revision and Controlled Recovery}
\label{sec:method:trials}

% \begin{algorithm}[t]
% \caption{\method{} recovery at stage $m$}
% \label{alg:cadre}
% \small
% \renewcommand{\algorithmicindent}{1em}
% \begin{algorithmic}[1]
% \REQUIRE Anchor $\mathcal A_m$, fixed target $\tau_m$, reward $r_m$,
% evidence $\mathcal E_m$, memory $\mathcal M_m$, budget $B$, rounds $J$
% \IF{ordinary stall}
%   \STATE $\mathcal L^\star \leftarrow
%     \operatorname{SeedRetries}(\mathcal A_m,r_m,\tau_m)$
%   \STATE \textbf{if} $\mathcal L^\star\neq\varnothing$
%     \textbf{then return} $(r_m,\mathcal L^\star)$
% \ENDIF
% \FOR{$j=1,\ldots,J$}
%   \STATE $\mathcal D_m\leftarrow
%     \operatorname{Diagnose}(\mathcal E_m,\mathcal M_m)$
%   \STATE $r_m^{\mathrm H}\leftarrow
%     \operatorname{Revise}(r_m,\mathcal D_m,\mathcal M_m)$
%   \STATE $r_m^{\mathrm E}\leftarrow
%     \operatorname{Redesign}(
%     \operatorname{Isolate}(\tau_m,\mathcal E_m,\mathcal D_m,\mathcal M_m))$
%   \STATE Validate pair; stop if invalid; record predictions
%   \STATE $\mathcal T_m\leftarrow
%     \operatorname{MatchedTrials}(
%     \mathcal A_m,\{r_m^{\mathrm H},r_m^{\mathrm E}\},\tau_m,B)$
%   \STATE $q^\star\leftarrow
%     \operatorname{SelectEligible}(\mathcal T_m,\tau_m)$
%   \STATE $\mathcal M_m\leftarrow
%     \operatorname{UpdateMemory}(\mathcal M_m,\mathcal D_m,\mathcal T_m)$
%   \STATE \textbf{if} $q^\star\neq\varnothing$
%     \textbf{then return}
%     $(r_m^{(q^\star)},\mathcal L_m^{(q^\star)})$
% \ENDFOR
% \STATE Retain $\mathcal A_m$ and stop
% \end{algorithmic}
% \end{algorithm}

\method{} generates two reward candidates from the diagnosis following
unsuccessful unchanged-reward seed retries or detected prerequisite
regression (\cref{sec:method:diagnose}).
\emph{History-conditioned revision} changes the inputs, soft gates, or
composition of the current reward using the diagnosis and intervention
record. \emph{Evidence-only redesign} generates fresh progress diagnostics
in a separate context containing stage requirements, the measurement
interface, physical failure observations, and implementation-free prior
predictions and outcomes. These strategies produce candidate rewards
$r_m^{(q)}$, $q\in\{\mathrm H,\mathrm E\}$, for the same fixed stage target.
Their inputs and edit scopes are specified in the supplementary material.

Admission checks program execution, effects on the learner signal, and
preservation of every other stage's expanded reward. Parent and candidate
programs are also replayed through the training reward wrapper on recorded
trajectories. Both candidates must pass before matched trials begin.
Each restores $\mathcal A_m$, including its saved random streams
$\Xi_m^0$, under the same learner configuration, reset protocol,
evaluation pool, and maximum training budget $B$. At evaluation
updates $u\leq B$, the learner states and promotion times are:
\begin{align}
  \mathcal L_m^{(q)}(u)
    &=\operatorname{Train}_u(\mathcal A_m,r_m^{(q)}),
    \label{eq:matched-trials}\\
  u_q&=\min\{u:\widehat p_m(\mathcal L_m^{(q)}(u))\geq\rho\},
    \label{eq:promotion-time}
\end{align}
where $\widehat p_m$ is the fixed-target attainment rate, $\rho$ the
promotion threshold, and $u_q=\infty$ if the branch never promotes.
Admission and execution details are given in the supplementary material.

Among eligible promoted branches $\mathcal P_m$, selection follows:
\begin{equation}
  q^\star\in\arg\min_{q\in\mathcal P_m}u_q,
  \label{eq:candidate-selection}
\end{equation}
with ties resolved by target attainment and retention, followed by a
fixed preference for history-conditioned revision.
Selection without promotion requires a predefined improvement over the
fixed baseline and satisfaction of the applicable retention checks.
Training resumes with the selected reward and its complete learner state.
A round without a winner contributes its trial outcomes to memory
to guide the next round from the same anchor.
This process continues until a candidate is selected or the round budget
is exhausted, at which point training stops.
\section{Experiments}
\label{sec:experiments}

% Main performance tables are defined with the experiment text.
\begin{table*}[t]
\centering
\begin{minipage}[t]{0.485\textwidth}
\centering
\caption{\textbf{Results on IsaacSim.} Full-task success (SR, \%) and
total training cost (Steps, $\times10^{6}$ environment steps), including
main training, seed retries, and all reward-candidate branches. A superscript $\dagger$ indicates that the task-specific
maximum training budget was reached.}
\label{tab:main}
\setlength{\tabcolsep}{2.5pt}
\resizebox{\linewidth}{!}{%
\begin{tabular}{@{}p{8em} *{3}{S[table-format=3.1,round-mode=places,round-precision=1] S[table-format=3.1]}@{}}
\toprule
\multicolumn{1}{l}{\multirow[l]{2}{*}{Task}}
& \multicolumn{2}{c}{CurricuLLM~\cite{ryu2025curricullm}}
& \multicolumn{2}{c}{HARBOR~\cite{li2026harbor}}
& \multicolumn{2}{c}{\method{} (ours)} \\
\cmidrule(lr){2-3}
\cmidrule(lr){4-5}
\cmidrule(lr){6-7}
& {SR} & {Steps} & {SR} & {Steps} & {SR} & {Steps} \\
\midrule
Close Drawer   & 100.0 & 24  & 99.8 & 110 & 100.0 &  14 \\
Open Drawer    & 99.6 & 52  & 100.0 & 130 & 100.0 &  44 \\
Pick and Place & 0.0  & 500$\dagger$ & 99.8 & 418 & 98.4 & 393 \\
Stack Two Cubes & 0.0 & 500$\dagger$  & 0  & 500$\dagger$  &  92.0 & 304 \\
Insert-Drawer & 0.0 & 600$\dagger$  & 0.0   & 600$\dagger$ &  98.1 & 152 \\
Insert-Microwave & 0.0 & 600$\dagger$  & 0.0   & 600$\dagger$ &  97.6 & 122 \\
\bottomrule
\end{tabular}}
\end{minipage}\hfill
\begin{minipage}[t]{0.485\textwidth}
\centering
\caption{\textbf{Results on ManiSkill.} Full-task success (SR, \%) and
total training cost (Steps, $\times10^{6}$ environment steps), including
main training, seed retries, and all reward-candidate branches.}
\label{tab:maniskill}
\setlength{\tabcolsep}{2.5pt}
\resizebox{\linewidth}{!}{%
\begin{tabular}{@{}p{8em} *{3}{S[table-format=3.1,round-mode=places,round-precision=1] S[table-format=3.1]}@{}}
\toprule
\multicolumn{1}{l}{\multirow[c]{2}{*}{Task}}
& \multicolumn{2}{c}{CurricuLLM~\cite{ryu2025curricullm}}
& \multicolumn{2}{c}{HARBOR~\cite{li2026harbor}}
& \multicolumn{2}{c}{\method{} (ours)} \\
\cmidrule(lr){2-3}
\cmidrule(lr){4-5}
\cmidrule(lr){6-7}
& {SR} & {Steps} & {SR} & {Steps} & {SR} & {Steps} \\
\midrule
Close Drawer   & 99.3 & 58 & 98.7  & 146 & 99.4  & 23 \\
Open Drawer    & 87.6 & 76 & 100.0 & 143 & 100.0 & 59 \\
Poke Cube Push & 0.0 & 500$\dagger$ & 96.3 & 250 & 98.7  & 216 \\
Place Cube     & 0.0 & 500$\dagger$ & 99.3  & 383 & 100.0 & 196 \\
Stack Cube     & 0.0 & 500$\dagger$ & 0.0 & 500$\dagger$ & 95.1  & 293 \\
\bottomrule
\end{tabular}}
\end{minipage}
\end{table*}

\subsection{Experimental Setup}
\label{sec:experiments:setup}

We evaluate \method{} on six manipulation tasks in IsaacSim \cite{nvidia_isaac_sim} and five
tasks in ManiSkill \cite{tao2025maniskill3} (\cref{tab:main,tab:maniskill}), covering
articulated-object manipulation, pick-and-place, pushing, stacking, and
their sequential composition. For each task, all compared methods are assigned the same maximum total environment-interaction budget, while the budget vary across tasks. We conduct three runs with
distinct initial reward functions and train policies with PPO. Policies
observe robot and scene states and output end-effector pose increments
and gripper commands. Training decisions and checkpoint selection use
fixed validation pools. Each selected policy is evaluated deterministically
over $4{,}096$ rollouts from a separate pool of held-out initial states,
using the original full-task success criterion and task horizon.
We report the mean success rate (SR) and mean total training cost across
the three runs. Training cost is measured in millions of environment
steps and includes the main learner, exploration-seed retries, and all
reward-candidate branches. Further training details are provided in
the supplementary material.

\subsection{Task Performance and Training Cost}
\label{sec:experiments:performance}

We compare \method{} with HARBOR~\cite{li2026harbor} and
CurricuLLM~\cite{ryu2025curricullm} separately on IsaacSim and ManiSkill.
Within each simulator, all methods use the same task scenes and full-task
success criteria. HARBOR is directly integrated with our environments.
We disable its task-library retrieval to avoid supplying existing reward
implementations for evaluated tasks. Its general reward-tuning heuristics,
reward generation and revision, fresh-policy training for each candidate,
visual rollout analysis, trial history, and candidate selection are
retained. CurricuLLM generates curricula and transfers policies across
subtasks.

\smallskip
\noindent \textbf{IsaacSim.}
\method{} achieves consistently high success across the task suite, with the advantage depending strongly on task structure
(\cref{tab:main}). 
All methods achieve near-perfect performance on Close Drawer and
Open Drawer, which indicates that the baselines can learn basic
articulated-object interactions.
HARBOR slightly outperforms \method{} on pick and place, but CurricuLLM
does not complete the task.
The clearest performance gap emerges on stacking and insertion.
\method{} reliably completes both tasks, but neither baseline succeeds
despite using more training interactions.
These results suggest that coordinating transitions between interactions
poses a greater challenge than learning each interaction in isolation.
Success on standalone drawer manipulation does not imply success on
drawer insertion because access is only the first prerequisite.
The gripper must subsequently switch from the drawer to the object
and transport it to the destination before release.
Stacking presents a related challenge because support must transfer
from the gripper to the surface beneath the object.
An intermediate behavior must therefore establish the conditions needed
for the next event without preserving those that prevent completion.
A stable grasp enables transport but must end for placement to succeed.
\method{} makes these changes explicit through ordered physical targets and diagnoses the earliest blocked event when the sequence stops advancing.

\smallskip
\noindent \textbf{ManiSkill.}
The same separation appears in a second simulator
(\cref{tab:maniskill}). \method{} performs reliably throughout the suite.
HARBOR is competitive on drawer manipulation, pushing, and placement,
but only \method{} completes stack cube. CurricuLLM succeeds on the
drawer tasks but does not complete the remaining tasks.
The placement-stacking contrast is informative: strong
placement performance alone does not ensure that a policy can establish
and preserve the support relation required by stacking.
Physical targets distinguish failures in transport, support and release
to provide a common diagnostic structure across task suites.

\begin{figure}[t]
  \centering
  \includegraphics[width=\columnwidth]{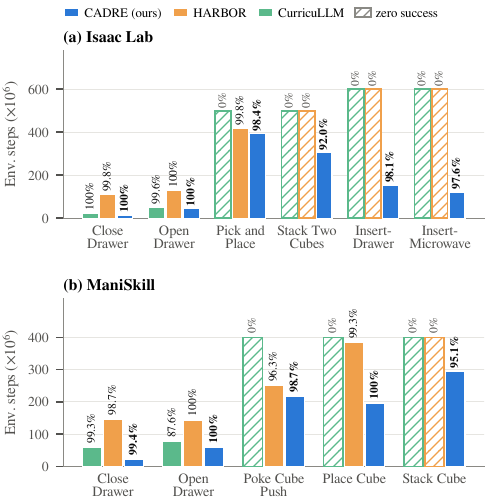}
  \caption{\textbf{Training cost and task success on IsaacSim (top) and
  ManiSkill (bottom).} Bar heights show total
  training interactions, including main training, seed retries, and all
  reward-candidate branches. Labels show full-task success rates; hatching
  indicates zero reported success. Values are from \cref{tab:main,tab:maniskill}.}
  \label{fig:steps}
\end{figure}

\smallskip
\noindent \textbf{Curriculum transfer needs verified prerequisites.}
CurricuLLM samples task codes, evaluates candidate policies using rollout
statistics and subtask descriptions, and transfers the selected policy
to the next subtask~\cite{ryu2025curricullm}. This supplies useful task
ordering and policy reuse, but selecting the best available candidate
does not establish that a prerequisite has been mastered. 
Subsequent training inherits an unresolved weakness when no candidate
completes a required interaction. This weakness can be difficult to diagnose
from aggregate trajectory statistics because they may obscure the sequence
of contact, transport and release.
The observed gap on composed tasks is consistent with this limitation.
\method{} requires attainment of an executable physical target before
promotion and continues to evaluate earlier targets after promotion.
When progress fails, it can distinguish a missing current skill from a
lost prerequisite and recovery to the earliest blocked event.

\smallskip
\noindent{\textbf{Reward repair requires a stable behavioral target.}
HARBOR uses rollout inspection and accumulated experience to guide reward
revision~\cite{li2026harbor}.
Its strong pushing and placement results demonstrate the value of this
feedback.
Composed tasks introduce an additional challenge because an unsuccessful
rollout can reflect several missing events.
Broad reward revision may therefore fail to identify the prerequisite
that blocks subsequent behavior.
\method{} addresses this ambiguity through intermediate physical targets
constructed from interaction rules.
These targets localize failures and provide fixed criteria for evaluating
repairs within the affected stage.
Candidate repairs start from a shared stage-entry learner state to make
their effects comparable.
HARBOR does not enforce this combination of constraints in its reward search.
The comparison must also be interpreted in light of the available
prior knowledge.
HARBOR reports that human-provided staging heuristics are important for
its stacking results~\cite{li2026harbor}.
Our comparison excludes that experience library and therefore evaluates
reward adaptation under this restricted setting.
The structured recovery process in \method{} offers a plausible explanation
for its observed advantage.}

\smallskip
\noindent \textbf{Training cost.}
\method{} uses fewer total training interactions than either baseline
on every task, counting all seed retries and reward-candidate branches
(\cref{fig:steps}). The advantage also holds where both methods achieve
high success: ManiSkill Place Cube requires roughly half of HARBOR's
training interactions, while the drawer tasks also show substantial
savings at comparable success. Thus, the cost difference is not confined
to unsuccessful baseline runs.
In our HARBOR implementation, each reward candidate trains a fresh policy,
repeatedly incurring the cost of acquiring earlier skills. Stage-entry
recovery provides a concrete route to savings: each \method{} repair
branch reuses the acquired skill prefix and spends its budget on the
diagnosed transition. Continuing from the selected reward and learner
state also retains the progress made during the repair trial.

\subsection{Stage-Local Recovery Analysis}
\label{sec:experiments:recovery}

\paragraph{A valid curriculum can still stall.}
\cref{tab:recovery_breakdown} shows that stalls arise in manipulation
sequences, while neither standalone drawer task stalls. Every Pick and
Place initialization encounters stalls, and recovery is also needed
in stacking and insertion. This distribution shows
that an ordered curriculum does not by itself make each transition
learnable: even a task with high final success can require repeated
intervention. Recovery is therefore relevant both to tasks on which the
baselines fail and to making a workable initialization finish training.

\smallskip
\noindent \textbf{Separate exploration failure from reward intervention.}
Some ordinary stalls recover with the reward unchanged, establishing that
a different exploration trajectory can reach the existing target;
a stall alone is insufficient evidence that the reward must change.
Most detected stalls, however, are resolved through reward intervention,
with selected repairs coming from both history-conditioned revision
and evidence-only redesign. The selection of both strategies
supports retaining two forms of intervention: a local revision can reuse
useful guidance, while a fresh design can explore a different construction
without inheriting the current reward implementation. The table
describes selected recoveries, rather than the success rate of either
strategy in isolation.

\begin{table}[t]
    \centering
    \small
    \caption{\textbf{Stall types and recovery mechanisms on IsaacSim.}
    Each task uses three reward initializations.
    Stalled runs counts initializations encountering a stall.
    Ordinary and Regression count ordinary stalls and prerequisite
    regressions; Reseed, History, and Evidence count selected recoveries.
    All tasks includes Close Drawer and Open Drawer, which have no
    stalls and are omitted.}
    \label{tab:recovery_breakdown}
    \setlength{\tabcolsep}{2pt}
    \renewcommand{\arraystretch}{1.12}
    \begin{tabular*}{\columnwidth}{
        @{\extracolsep{\fill}}lccccc@{}
    }
\toprule
\multicolumn{1}{c}{\makecell[l]{Metric}}
& \makecell[c]{Pick and\\Place}
& \makecell[c]{Stack Two\\Cubes}
& \makecell[c]{Insert-\\Drawer}
& \makecell[c]{Insert-\\Microwave}
& \makecell[c]{\textbf{All}\\\textbf{tasks}} \\
\midrule
        Stalled runs
        & 3/3 & 2/3 & 2/3 & 1/3 & \textbf{8/18} \\
        \midrule
        Ordinary
        & 6 & 2 & 1 & 0 & \textbf{9} \\
        Regression
        & 0 & 0 & 2 & 1 & \textbf{3} \\
        \midrule
        Reseed
        & 2 & 0 & 1 & 0 & \textbf{3} \\
        History
        & 1 & 1 & 2 & 0 & \textbf{4} \\
        Evidence
        & 3 & 1 & 0 & 1 & \textbf{5} \\
        \bottomrule
    \end{tabular*}
\end{table}

\begin{figure}[t]
  \centering
  \includegraphics[width=\columnwidth]{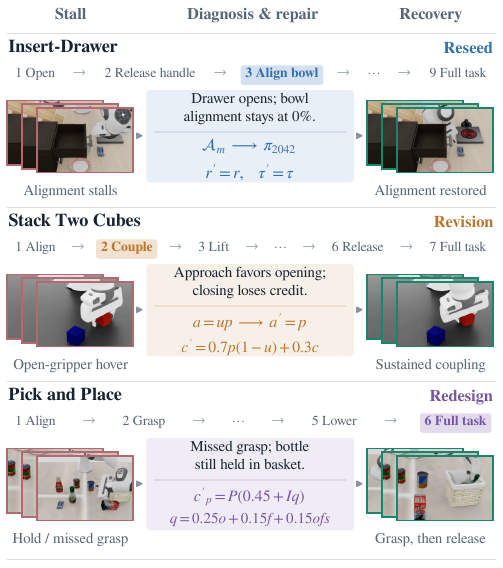}
  \caption{\textbf{Three recovery mechanisms.}
  Highlighted stages locate the stall; center cards show the intervention
  between stalled and recovered rollouts.}
  \label{fig:recovery_cases}
\end{figure}

\begin{figure*}[t]
  \centering
  \includegraphics[width=\textwidth]{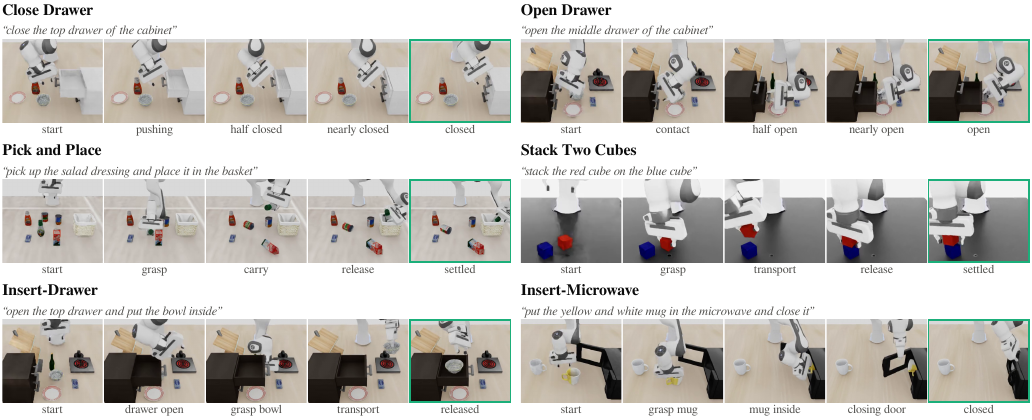}
  \caption{\textbf{Representative rollouts of \method{} on IsaacSim.}
  Each strip shows key frames from a successful evaluation episode, with the
  task description above and the final state outlined in green.}
  \label{fig:rollouts}
\end{figure*}

\suppressfloats[t]
\begin{figure}[t]
  \centering
  \includegraphics[width=\columnwidth]{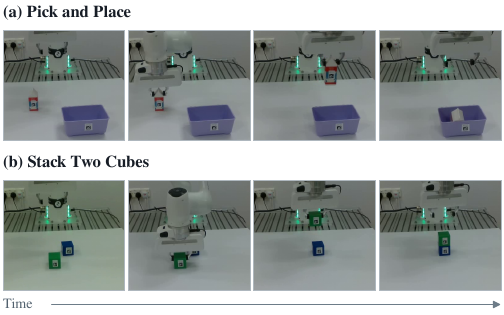}
  \caption{\textbf{Real-world executions.}
  Key frames of pick and place (top) and stack two cubes (bottom), ordered
  from left to right. The sequences show grasping, transport, and release
  into a container or onto a supporting cube.}
  \label{fig:real_robot}
\end{figure}

\smallskip
\noindent \textbf{Prerequisites must be checked after promotion.}
Prerequisite regressions occur in both Insert-Drawer and
Insert-Microwave. Thus, an earlier milestone
can become a bottleneck again when training moves to a new interaction.
Failure to monitor earlier targets can cause this regression to be
misdiagnosed as difficulty learning the active stage.
The reward revisions address an event that the policy can
no longer attempt because its prerequisites no longer hold.
Evaluating the whole milestone
sequence gives diagnosis a way to separate these cases. 
Every detected stall is eventually resolved under its unchanged
completion criterion. Recovery therefore confirms attainment of the
original target without relaxing the objective.
These stage-level outcomes complement the final
full-task success rates in \cref{tab:main}.
\cref{fig:recovery_cases} shows how the interventions
address distinct barriers to progress.
Reseeding tests whether new exploration can restore progress under the
unchanged reward.
Revision removes an incentive to keep the gripper open during coupling,
and redesign adds guidance for release at the destination.

\subsection{Qualitative and Real-World Results}
\label{sec:experiments:qualitative}
\label{sec:experiments:real_world}

The rollouts in \cref{fig:rollouts} show that the policies maintain
object coupling during transport and establish containment or support
upon release.
The required event order depends on the task.
The drawer must open before bowl placement, and the microwave must close
after mug placement and release.
These sequences highlight why goal proximity alone is insufficient to
verify completion.
An object can reach its destination while still held by the gripper,
but successful placement requires release with the intended containment
or support relation intact.
Physical
milestones capture this distinction and specify when earlier relations
must be preserved or ended. For real-world deployment, we use the same state-based observation
interface for pick and place and stack Two cubes in simulation and on
a physical robot. AprilTag-based calibration supplies object poses in
the robot frame. \cref{fig:real_robot} shows the resulting grasping,
transport, and release sequences. 

\subsection{Ablation Studies}
\label{sec:experiments:ablation}

We ablate recovery and diagnostic evidence on Insert-Drawer using four
initial reward functions (\cref{tab:ablation}). Without recovery, training records stalls and continues with the current reward. This variant achieves lower success despite consuming more training interactions. 
The gap indicates that additional training alone cannot reliably resolve
blocked transitions within an ordered curriculum.
Effective progression therefore requires a mechanism to identify and
repair these bottlenecks.
Without diagnosis, reward candidates receive only stage success rates,
mean returns, mean episode lengths, and prior trial outcomes. Removing
structured diagnosis and visual-physical evidence lowers success while
requiring more training interactions and agent rounds. Aggregate
statistics reveal weak progress, while stage-local behavioral evidence
helps identify the physical condition preventing the next event.
The results support using this evidence to direct reward revisions
toward the blocked condition. The recovery records also show successful seed retries with the reward and physical target unchanged
(\cref{tab:recovery_breakdown,tab:ablation}). These outcomes establish
that reward revision is unnecessary for some stalls. Trying alternative
exploration seeds first recovers such transitions without changing their guidance, while persistent ordinary stalls proceed to evidence-guided repair.

\begin{table}[t]
  \centering
  \small
  \caption{\textbf{Component ablations on Insert-Drawer.}
  Each variant uses four initial rewards. Mean steps include all
  training branches. Seed / L1 / L2 counts recoveries by reseeding,
  history-conditioned revision, and evidence-only redesign.}
  \label{tab:ablation}
  \setlength{\tabcolsep}{3pt}
  \renewcommand{\arraystretch}{1.12}
  \begin{tabular*}{\columnwidth}{@{\extracolsep{\fill}}lccc@{}}
\toprule
\multicolumn{1}{c}{\makecell[l]{Metric}}
& \makecell[c]{\method{}}
& \makecell[c]{w/o\\Recovery}
& \makecell[c]{w/o\\Diagnosis} \\
\midrule
    Final SR (\%) $\uparrow$     & 89.9      & 27.5 & 45.5      \\
    Mean steps ($\times10^{6}$) $\downarrow$  & 173       & 323  & 378       \\
    Seed / L1 / L2              & 1 / 1 / 2 & ---  & 1 / 1 / 0 \\
    Agent rounds                & 4         & 0    & 6         \\
    \bottomrule
  \end{tabular*}
\end{table}

% \section{Conclusion and Limitations}
\section{Conclusion}
\label{sec:conclusion}

We presented \method{}, a framework that uses fixed physical milestones
to diagnose and recover from stalls in agentic robot reinforcement
learning. Separating behavioral targets from reward guidance provides
stable criteria for evaluating interventions. Seed retries and
reward revisions reuse acquired skills by resuming from
stage-entry learner states. Experiments across Isaac Lab and ManiSkill
show improved task completion with fewer training interactions.

\smallskip
\noindent{\textbf{Limitations.}
Different causes may produce similar behavioral evidence, and successful reward intervention establishes restored progress rather than definitive causal attribution. Moreover, fixed milestones provide consistent evaluation criteria only insofar as their predicates faithfully capture the intended physical behavior. Addressing causal ambiguity and uncertainty in milestone verification remains an important direction.

\section*{LLM Usage Statement}
Claude Opus was used for task decomposition, curriculum and reward
generation, failure diagnosis, and reward revision. OpenAI Codex
assisted with manuscript drafting and polishing, and figure
and table preparation. 
Finish the main-paper floats, then use the remaining space for references.

\FloatBarrier
{
    % Keep bibliography entries intact and distribute the final page.
    \interlinepenalty=10000
    \bibcolumnbreakat{31}
    \small
    \bibliographystyle{ieeenat_fullname}
    \bibliography{main}
}
% WARNING: do not forget to delete the supplementary pages from your submission 
\clearpage
\setcounter{page}{1}
\maketitlesupplementary
\appendix
% \clearpage
% \twocolumn[{\raggedright\LARGE\bfseries Appendix\par\vspace{1em}}]

\section{Curriculum and Reward Initialization}
\label{supp:init}

\smallskip
\noindent{\textbf{Generation process.}
Initialization separates task decomposition from program generation.
The first agent phase grounds task requirements in scene entities and
articulated parts using measured geometry.
This decomposition specifies physical relations and their dependencies
together with entity bindings and final obligations.
After review, the second phase generates a reward program for each
relation and an ordered curriculum.
The resulting programs and stages undergo validation before training.}

\smallskip
\noindent{\textbf{Reward programs.}
Each program returns a score in $[0,1]$ together with a Boolean completion
predicate and named diagnostics in $[0,1]$.
The reward interpreter applies dependency gating and requires completion
to remain stable for three steps.
The initial task reward sums the interpreted relation scores.
Programs access measured object and gripper states together with robot
joint state.
Joint velocities allow a program to require a static robot.
Additional inputs include per-body initial height constants and declared
temporal registers.
Reward scores and diagnostics may read the policy action that produced
the state to penalize large commands.
Both the unclipped and clipped actions are available, with a zero command
used at reset.
Completion predicates and temporal registers read physical state only.
Stage targets and potentials follow the same restriction to keep
completion and $\Phi_m$ independent of the action.}

\smallskip
\noindent{\textbf{Curriculum specification.}
The curriculum contains $1$-$16$ intermediate stages followed by the
original task.
Each intermediate target is a stateless program that maps physical state
to a score $q_m(s)\in[0,1]$ and a predicate $\tau_m(s)$.
Stage horizons satisfy $H_m\leq H$, where $H$ is the task horizon.
Target hold durations satisfy $1\leq h_m\leq20$, and prerequisites follow
the declared stage order.
Each stage potential combines reward diagnostics or scores from the
current or earlier target programs.
These terms must satisfy the physical-state-only restriction above.
\Cref{eq:potential} defines their mixture using fixed weights.
Revised diagnostics are bound to the stage under repair.}

\smallskip
\noindent{\textbf{Generation rules.}
\cref{tab:curriculum-rules} lists the rule set shared by all evaluated tasks.
Rules C1-C3 constrain stage construction.
Rules C4-C8 specify manipulation events and transitions between objects.
Rules C9-C10 govern engagement and transport for held and pushed tools.
The physical interaction type and task requirements determine which
rules apply.
For each stage, the agent provides an audit that records the new physical
event together with the required success relations and tolerances.
This audit supports validation against the applicable rules.}

\smallskip
\noindent{\textbf{Validation.}
The validator first checks entity bindings and dependencies together
with permitted program inputs and target executability.
It evaluates reward programs, targets and potentials on captured states
to verify that numerical outputs are finite and lie in $[0,1]$.
Behavioral checks distinguish initial conditions from intended outcomes.
Intermediate targets and final relation programs must be incomplete
at the checked official initial states.
Final relation programs must be complete at the captured goal state.
Intermediate targets that declare success relations must also be complete
at that goal state unless they concurrently require grasp, contact
or transport events. The validator checks the stage audit against the decomposition to verify
success tolerances under C1.
It checks approach and grasp prerequisites together with relocation,
release and withdrawal order under C4-C10, including the applicable
tool rules.
Validation errors return to the generator for another attempt.
The accepted initialization is frozen and reused across compared methods.}

\begin{table*}[t]
  \centering
  \small
  \caption{\textbf{Curriculum generation rules.} Geometric quantities refer
  to measured scene geometry. Rules apply to the corresponding object and
  interaction; completed relations of other objects can be retained.}
  \label{tab:curriculum-rules}
  \renewcommand{\arraystretch}{1.12}
  \begin{tabular}{@{}p{0.17\textwidth}p{0.79\textwidth}@{}}
    \hline
    Rule & Requirement \\
    \hline
    C1: Success compatibility &
    A stage requiring an object's task-success relation uses the success
    tolerances or looser ones and adds no condition on that object, new or
    retained from an earlier stage, that no success state satisfies. Another
    object may meanwhile be aligned, coupled, lifted, or transported while
    earlier objects keep their completed relations. \\
    C2: One event &
    Each stage adds one new physical event to the preceding stage. \\
    C3: Relation targets &
    A stage specifies the relation reached, not the manner: no orientation,
    speed, height, grasp-location, or path requirement unless task success
    requires it, except the alignment and lift relations of C5 and the
    clearance of C8. \\
    C4: Approach &
    When the gripper turns to another object after release, the object's
    alignment stage is directly preceded by approach: the open gripper is
    over the object's horizontal footprint at the C8 withdrawal clearance
    and touches nothing, while earlier objects keep their relations. \\
    C5: Grasp &
    Each object transported by direct grasping is first reached in three
    consecutive stages: alignment (gripper open, within a few centimeters,
    oriented so that closing the fingers grips the object), coupling
    (opposing finger contacts), and lift (still coupled, lowest point
    approximately $1$\,cm above the destination's highest point). An object
    moved by a tool is never grasped directly. Under C9, this sequence
    applies to the held tool; C10 instead requires alignment and contact. \\
    C6: Relocation &
    When success places an object at a destination relation that does not
    hold initially, a transport stage precedes the first stage requiring
    that relation, including the original task. For direct grasping,
    transport follows lift: the object remains coupled and lies within
    the destination's horizontal footprint, or within one measured object
    size of the destination site horizontally. Tool-mediated transport
    follows C9 or C10. The destination relation is not yet required. \\
    C7: Release &
    A stage that first places a held object at its success relation is
    directly followed by a release stage: the relation still holds, the
    gripper is open, and no finger contacts the object. Objects moved by
    tools are not held; a release stage is needed only when task success
    requires an open gripper. \\
    C8: Withdraw &
    When another object follows, release is directly followed by
    withdrawal: the open gripper touches nothing, its lowest point clears
    the released object's top by one measured object height, and the
    released object keeps its relation. \\
    C9: Held tool &
    When the task requires pushing, poking, or pulling an object with a
    held tool, the tool receives the C5 stages, with lift approximately
    $1$\,cm above its resting surface. Transport replaces the footprint
    condition of C6: the tool remains coupled, no finger contacts the
    object, and the object has moved at least one measured object size
    toward the destination before the destination relation is required. \\
    C10: Pushed tool &
    When the gripper may move a tool without holding it and the tool moves
    the object, the tool is reached in consecutive alignment (gripper
    within a few centimeters) and contact (a robot link touches the tool)
    stages, without coupling or lift. Transport replaces the direct-grasp
    conditions of C6: the tool touches the object, no robot link touches
    the object, and the object has moved at least one measured object size
    toward the destination before the destination relation is required. \\
    \hline
  \end{tabular}
\end{table*}

\section{Curriculum Training}
\label{supp:training}

We use PPO to train the policy in our experiments. The actor and critic
each have two hidden layers of $256$ units. The following settings govern
curriculum training.

\smallskip
\noindent \textbf{Intermediate-stage rewards.}
At each control step, a target hold counter increments while
$\tau_m(s)$ is true and resets otherwise. Reaching $h_m$ consecutive
steps produces the unit bonus in \cref{eq:stage-reward} and ends the
training episode. The discount is $\gamma=0.98$. The continuation
potential is
\begin{equation}
  \widetilde\Phi_{m,t+1}=
  \begin{cases}
    0, & \text{at target or environment termination},\\
    \Phi_{m,t+1}, & \text{otherwise}.
  \end{cases}
  \label{eq:continuation-potential}
\end{equation}
Episodes reaching $H_m$ are truncated, retaining the potential and
bootstrapping the value from the pre-reset observation.

\smallskip
\noindent \textbf{Training transitions.}
The first $30$ PPO updates after entering a promoted stage train the
critic with the actor frozen. After the first promotion, each training
world rehearses the preceding stage with probability $0.25$ at reset,
using that stage's potential, target, and horizon.
Rehearsal episodes are recorded separately from current-stage training.
At each stage and reset-context entry, the anchor stores the policy and
critic parameters, optimizer state, saved random-stream states, and
associated reward version.

\smallskip
\noindent \textbf{Reset schedule.}
A demonstration-free bank supplies settled starts at near
($0.05$-$0.10$\,m), middle ($0.10$-$0.20$\,m), and far
($0.20$-$0.35$\,m) distances, followed by the original starts.
Before reaching the original level, $30\%$ of training resets sample
original starts. Intermediate stages train at the near level.
Distance advances during full-task training.

\smallskip
\noindent \textbf{Evaluation and promotion.}
The deterministic policy is evaluated every $100$ PPO updates on $50$
episodes per cohort. The primary cohort uses fixed held-out starts at
the current distance; at the original level it uses the original
validation pool. A separate cohort evaluates original starts.
Evaluation reports every stage target and native task success, using
the task horizon and recording intermediate target attainment.
A single primary-cohort target rate of at least $0.8$ promotes an
intermediate stage. Earlier targets are recorded for diagnosis.
Validation and final-test pools contain $50$ and $4{,}096$ fixed initial
states, respectively, with disjoint seeds. Each final policy is evaluated
once per test state.

\smallskip
\noindent \textbf{Full-task reward and stopping.}
The last stage uses the task horizon and the current task reward $R$,
initialized to the sum of the relation scores in $R_0$.
At a native-success terminal, an absorbing-success value is added:
\begin{equation}
  r_t^{\mathrm{full}}
  = R_{t+1}\left(1+\frac{\gamma}{1-\gamma}u_{t+1}\right),
  \label{eq:full-task-reward}
\end{equation}
where $R_{t+1}$ is the task reward at the next state and $u_{t+1}$ is
one at a native-success terminal and zero otherwise.
Passing at the current distance advances the reset level, and passing
at the original level marks mastery.
The reset level also advances after three evaluations without a gain
of at least $0.1$ in native success. Throughout full-task training, we track the checkpoint with the highest
validation success rate from the original start distribution.
A best success rate of at least $0.5$ enables early stopping.
We stop training and retain the best checkpoint after either two evaluations
with success rates at least $0.15$ below the best or five evaluations
without a gain of at least $0.1$.

\section{Failure Detection and Diagnosis}

\subsection{Recovery Triggers}
\label{supp:stall}

A stage attempt triggers recovery after five valid evaluations without
promotion, provided that the last evaluation is below the promotion threshold.
When the best target rate in the last five evaluations improves by at
least $0.1$ over the preceding best, the observation window is extended,
up to ten evaluations per attempt. For the initial five-evaluation
window, the first rate serves as the comparison baseline.
We check for prerequisite regression during the first two evaluations
after promotion using the promoting evaluation as the reference.
Regression is flagged when the preceding target attainment rate falls
below half its reference value and the current target attainment rate
has improved by less than $0.1$ relative to the same reference.
Both triggers preserve the stalled checkpoint and evaluation evidence.
The learner parameters $\Theta_m^0$ in \cref{eq:stage-anchor} include
the policy and critic parameters. Recovery restores those parameters,
optimizer state, and saved random streams. The intervention history and
cumulative training costs are retained across restores, with at most
three restores per stage and reset context.

\subsection{Exploration Retries}
\label{supp:reseed}

An ordinary stall first launches two unchanged-reward branches from the
same stage-entry anchor. Branch seeds have the form $s_0+1000k$, with
distinct indices across successive retry rounds. These seeds govern
policy sampling and reset samplers; evaluation uses the fixed validation
seeds. Each branch has the same environment count, topology, learning
settings, and reset protocol as the main learner, with a budget of at
most $1000$ PPO updates. Stage promotion uses the single-evaluation
criterion in \cref{supp:training}.
The earliest certified promotion by training update wins, with ties
resolved by the higher target rate. The winning branch supplies its
complete learner state for continued training. If neither branch
promotes, the pending diagnosis examines the preserved failure evidence
and initiates reward generation. Prerequisite regression enters diagnosis
directly. Retry updates are included in cumulative training costs.

\subsection{Diagnostic Evidence}
\label{supp:evidence}

The evidence packet spans the evaluation window of the stalled stage
and includes five checkpoints spaced $100$ updates apart.
Each checkpoint contributes fixed-pool attainment rates for all stage
targets and the native success rate together with one complete recorded
evaluation episode.
Each episode supplies numerical key fields at every recorded control
step, including actions, physical state, and diagnostics, together with
RGB material indexed by control step. The five recorded episodes
complement the $50$-episode outcome statistics at each checkpoint.

The reward evidence expands the current learner signal into its
diagnostics, gates, and composition. CPU replay through the actual
training reward wrapper computes the signal on each recorded evaluation
prefix, stopping at the corresponding training-episode boundary.
This connects the observed physical transition to the incentives the
stage supplies.

Before diagnosis, intervention memory is retrieved for the compatible
stage context and frozen into the evidence packet. It contains earlier
hypotheses, proposed changes, physical predictions, and measured trial
outcomes, with a preferred budget of $8000$ text tokens and a maximum of
$12000$. The diagnosis $\mathcal D_m$ in \cref{eq:diagnosis-map} identifies
the earliest blocked event, distinguishes
an unavailable downstream opportunity from a failed attempted transition,
and records a hypothesis, an alternative explanation, a predicted
physical change, and a falsification criterion. These predictions are
subsequently compared with candidate outcomes.

\section{Reward Revision and Recovery}

\subsection{Candidate Generation}
\label{supp:levels}

Each round produces one history-conditioned structural revision (L1)
and one isolated redesign (L2).
The L1 call receives the current reward programs and completed diagnosis
together with the learning history.
The intervention record and previous trial review provide additional
context for the revision.
L2 must alter the reward structure through changes to connected inputs,
soft gates or the composition of progress terms.
Coefficient adjustments or univariate remappings alone do not qualify
as structural revisions.
The redesign uses a separate call with a restricted input packet:
physical task obligations and fixed parameters, the measurement interface,
physical failure observations, observations extracted from the diagnosis,
and implementation-free previous predictions and outcomes. Physical
observations are sampled as adjacent pairs near the beginning, middle,
and end of each cited trajectory. The packet excludes the current reward
implementation, expanded terms, patches, and sibling candidates.
The agent writes fresh outputs for the current stage, which are compiled
into diagnostics bound to that stage. During full-task recovery, edits
affect the task reward contributions while intermediate-stage teaching
signals retain their expanded expressions.

\begin{figure*}[t]
  \centering
  \includegraphics[width=\textwidth]{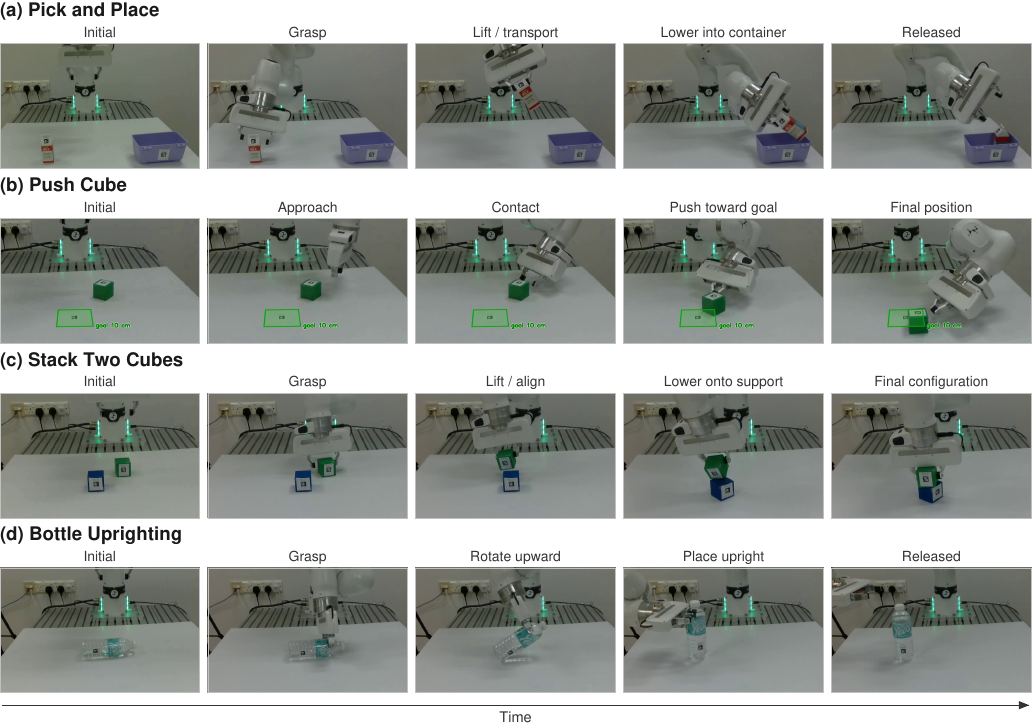}
  \caption{\textbf{Real-world execution sequences.}
  Key frames show (a) picking and placing a cube into a container,
  (b) pushing a cube toward the marked goal region,
  (c) positioning one cube on top of another, and
  (d) rotating a horizontal bottle upright and releasing it.
  Frames in each row progress from left to right along the shared time axis.}
  \label{fig:supp-real-rollouts}
\end{figure*}

\subsection{Admission and Replay}
\label{supp:programs}

A candidate must compile, preserve the fixed task structure and physical
interface, and change the current learner signal. Stage targets, hard
events, registers, dependencies, geometry, success criteria, mixture
weights, learner settings, resets, and termination remain fixed.
The compiler expands reward expressions through their shared definitions
and checks equality for every other stage. Both the parent and candidate
are replayed through the actual training reward wrapper on recorded
temporal sequences, establishing their reward values on the cited
evidence. The effective intervention is classified from the expanded
learner graph.

Both L1 and L2 must pass admission before a comparison starts.
An edit with no effect on the learner signal is rejected, as is a
candidate identical to a previously tested failed reward.

\subsection{Matched Trials, Selection, and Regeneration}
\label{supp:trials}

Each candidate restores the stage-entry anchor and trains on its own GPU
for at most $B=1000$ PPO updates. Branches preserve the main learner's
environment count, topology, learning settings, reset protocol, and
evaluation pools. At a branch's promotion update $U$, its peer stops at
the first evaluation boundary at or after $U$. Selection compares
training updates and fixed evaluation outcomes. A branch that reaches a
stall or regression recovery endpoint is ineligible for adoption.
All branch updates are included in cumulative training costs.

Among eligible promoted branches, the earliest promotion update wins.
For branches tied at that update, selection retains those within $0.05$
of the best target rate, then within $0.05$ of the best retention delta,
and finally prefers L1. Promotion takes precedence over earlier-target
retention; retention still enters this tie-breaking rule.

For a nonpromoted branch $q$, let $\bar p_{k,c}^{(q)}$ be the target rate
averaged over its last three valid evaluations, for target $k$ and cohort
$c$. The full-task target is native success.
Reference rates $p_{k,c}^{0}$ are frozen before the comparison under
the same evaluation context. Define
\begin{align}
  \Delta_q
    &=\bar p_{m,\mathrm{primary}}^{(q)}
      -p_{m,\mathrm{primary}}^{0},\\
  d_q
    &=\min_{\substack{k\in\mathcal K_m\\c\in\mathcal C}}
      \bigl(\bar p_{k,c}^{(q)}-p_{k,c}^{0}\bigr),
\end{align}
where $\mathcal C$ contains the primary and original-start cohorts.
For intermediate stages, $\mathcal K_m$ contains all preceding targets;
for the full task, $\mathcal K_m$ is empty and $d_q=0$, with preceding
targets recorded as diagnostics.
A nonpromoted branch qualifies when $\Delta_q\geq0.1$ and $d_q\geq-0.1$.
Among qualifying branches, selection keeps those within $0.05$ of the
best primary target rate and then prefers L1.

We adopt the selected reward together with its complete learner state.
A round with no qualifying branch retains the anchor and records the
predictions, measured rates and outcomes of all trials in intervention memory.
This memory informs a new diagnosis and L1/L2 generation round from the
same anchor, with L2 receiving the physical experience projection.
Regeneration begins immediately after review without intervening learner
updates.
Each stall permits at most three reward rounds before training stops
if no branch qualifies.

\section{Experiment Details}
\label{supp:details}

\subsection{Real-World Setup}
\label{supp:real}

\smallskip
\noindent\textbf{Robot platform and control.}
Real-world experiments use a 7-DoF Franka Research~3 arm with the Franka Hand parallel
gripper. Policies run at 20\,Hz, with a measured median control period of 50\,ms. Each
end-effector pose increment is converted into a Cartesian twist limited to 0.15\,m/s and
0.6\,rad/s for stacking, and to 0.12\,m/s and 0.36\,rad/s for pick and place. The twist is
mapped to joint velocities through the Jacobian pseudo-inverse, with a null-space term that
pulls the arm toward its start posture. For safety, end-effector targets are confined to a
workspace box and kept at least 5\,mm above the table. Motion stops when the estimated
external force exceeds 20\,N for stacking or 25\,N for pick and place, or when the
controller detects a collision above 30\,N. An operator keeps a hand on the emergency stop
throughout.

\smallskip
\noindent\textbf{Perception and calibration.}
A single fixed Intel RealSenseD435IF camera observes the workspace. Object poses are estimated from AprilTags. Tags are detected within a fixed image region, which is upsampled
by a factor of two for the cube tags. Detected poses pass through a three-frame median
filter, and yaw jumps larger than $15^\circ$ are rejected. An episode aborts if a tracked
tag is lost for 2\,s. The camera is calibrated in an eye-to-hand configuration: a board of
six 4\,cm AprilTags is mounted on the gripper and observed at 20 robot poses, and the
camera-to-base transform is solved with Tsai's hand-eye method.

\smallskip
\noindent\textbf{Execution visualizations.}
Figure~\ref{fig:supp-real-rollouts} presents representative manipulation sequences
recorded on the physical robot, covering object relocation, pushing, stacking,
and reorientation.
In pick and place, the gripper establishes a grasp, lifts and transports the object
toward the container, and lowers it before opening to leave the object inside.
For pushing, the gripper approaches the cube and uses contact to translate it
toward the marked goal region.
The stacking sequence shows the robot grasping the movable cube, lifting it clear
of the table, aligning it above the supporting cube, and lowering it into the
displayed stacked configuration. The final frame shows the gripper still adjacent
to the upper cube.
For bottle uprighting, the gripper grasps the initially horizontal bottle,
rotates it upward, places it upright on the table, and releases it.

Across these examples, progress is characterized by changes in the relations
between the gripper, the manipulated object, and its support or destination.
The sequences highlight contact establishment, object coupling during transport
or reorientation, and placement followed by release. These observable events
provide a physical interpretation of the milestones used in our curriculum and
connect the simulation task decomposition to the manipulation sequences recorded
on the robot. Key frames emphasize these transitions and are sampled at nonuniform
time intervals; the shared arrow indicates chronological order within each row.

\end{document}